\documentclass[10pt,twocolumn]{article}
\usepackage[margin=1.85cm]{geometry}
\usepackage{amsmath,amssymb,amsthm,bm,mathtools}
\usepackage{graphicx,booktabs,tabularx,array,natbib,url}
\usepackage[colorlinks=true,linkcolor=blue,citecolor=blue,urlcolor=blue]{hyperref}

\newtheorem{theorem}{Theorem}
\newtheorem{lemma}{Lemma}
\newtheorem{corollary}{Corollary}
\newcommand{\Vol}{\mathrm{Vol}}
\newcommand{\op}{\mathrm{op}}
\newcommand{\rank}{\mathrm{rank}}
\newcommand{\Hess}{\nabla_x^2}
\newcommand{\E}{\mathbb{E}}
\title{\textbf{From Black-Box Power Laws to Geometric First Principles: Deriving Neural Scaling Laws via Dynamic Extremum Mapping and Null-Space Capacity}}
\author{
  Shengjian Chen \\
  Intelligent Robotics Center, Ji Hua Laboratory, Foshan, 528200, China \\
  \texttt{chshengj@mail2.sysu.edu.cn}
}
\date{}

\begin{document}
\maketitle

\begin{abstract}
Empirical scaling laws reveal that deep neural network test loss decays predictably as a power law in parameter count $N$, dataset size $D$, and compute $C \approx 6ND$. However, existing theoretical accounts rely largely on infinite-width limits or linearized kernel spectra, leaving open how finite parameter budgets and response-surface geometry govern scaling transitions. Building upon the Homogeneous Extremum Solver (HES) framework, we derive neural scaling laws from geometric first principles. By combining Riemannian manifold covering bounds with second-order local flatness ($\nabla_x h = \mathbf{0}$), we prove that stationary extremum alignment doubles the data scaling exponent from $\alpha_D^{\mathrm{std}} = 1/d_{\mathrm{int}}$ to $\alpha_D^{\mathrm{HES}} = 2/d_{\mathrm{int}}$, while minimum-norm null-space selection drives excess spatial Hessian curvature down toward an intrinsic manifold floor $\kappa_\infty$. Furthermore, rank-nullity conservation identifies an exact phase boundary $P_{\mathrm{eff}}(N) = d_{\mathrm{int}} M_{\mathrm{anc}}(D)$ separating over-parameterized alignment from capacity saturation, yielding quantitative compute-optimal allocation rules. Controlled manifold experiments verify our double-exponent scaling, curvature decay, and $(N,D)$ phase transitions.
\end{abstract}

\vspace{0.5em}

\section{Introduction}
Empirical scaling laws have transformed deep learning into a predictable engineering discipline, demonstrating that test loss decays smoothly as a power law with respect to model parameters $N$, dataset size $D$, and compute budget $C \approx 6ND$ \citep{kaplan2020scaling,hoffmann2022training}. Despite their central role in allocating large-scale training compute, the underlying geometric mechanisms governing these power laws remain only partially understood.

Existing theoretical analyses approach scaling primarily through asymptotic kernel spectra or infinite-width approximations. \citet{sharma2022scaling} linked scaling exponents to the intrinsic dimension $d_{\mathrm{int}}$ of the data manifold via piecewise linear approximations, while \citet{bahri2024explaining} and \citet{maloney2022solvable} characterized variance-limited and resolution-limited regimes using linearized random-feature and Neural Tangent Kernel (NTK) spectra. However, infinite-width spectral theories leave open how \emph{finite} parameter budgets constrain response-surface modulation in input space, why data scaling accelerates under locally flat representations, and where sharp capacity-saturation boundaries arise.

In this work, we derive neural scaling laws from geometric first principles within the \emph{Dynamic Extremum Mapping} and \emph{Homogeneous Extremum Solver (HES)} framework \citep{chen2026extremum}. Our four main contributions are summarized as follows:
\begin{itemize}
  \item \textbf{Double-Exponent Data Scaling ($\alpha_D^{\mathrm{HES}} = 2/d_{\mathrm{int}}$):} By pairing Riemannian manifold covering bounds with first-order spatial stationarity ($\nabla_x h = \mathbf{0}$), we prove that second-order local flatness doubles the data scaling exponent over standard non-stationary interpolation ($\alpha_D^{\mathrm{std}} = 1/d_{\mathrm{int}}$).
  \item \textbf{Algebraic Capacity Phase Boundary:} Using rank-nullity conservation on tangent stationarity constraints, we establish the exact phase boundary $P_{\mathrm{eff}}(N) = d_{\mathrm{int}} M_{\mathrm{anc}}(D)$ separating over-parameterized extremum alignment from capacity-saturated plateaus.
  \item \textbf{Curvature Floor Decomposition \& Quantitative Compute Rules:} We show that minimum-norm null-space selection decays excess spatial Hessian curvature toward an intrinsic manifold floor $\kappa_\infty$, yielding closed-form compute-optimal allocation rules under $C \approx 6ND$.
  \item \textbf{Quasi-Stationary Crossover \& Real-Manifold Validation:} We establish a crossover law (Corollary~1) characterizing how residual gradient norms bridge ideal $2/d_{\mathrm{int}}$ acceleration and standard $1/d_{\mathrm{int}}$ scaling on discrete real-world representations, validated via unsupervised dimension estimation on UCI Digits.
\end{itemize}

\section{Related Work}

\paragraph{Empirical Scaling Laws and Compute Allocation.}
\citet{kaplan2020scaling} first demonstrated smooth power-law scaling across orders of magnitude in parameters, dataset size, and compute, building on critical batch-size analyses by \citet{mccandlish2018empirical}. \citet{hoffmann2022training} refined these exponents via the Chinchilla compute-optimal rule ($N_{\mathrm{opt}} \propto D_{\mathrm{opt}} \propto C^{0.5}$), while \citet{sorscher2022beyond} showed that geometric data pruning can beat standard power-law data scaling.

\paragraph{Theoretical Accounts of Neural Scaling.}
To explain power-law exponents theoretically, \citet{sharma2022scaling} modeled neural networks as piecewise linear approximations over manifolds of intrinsic dimension $d_{\mathrm{int}}$, obtaining $\alpha_D = 1/d_{\mathrm{int}}$ (or $4/d_{\mathrm{int}}$ under smooth regression assumptions). \citet{bahri2024explaining}, \citet{maloney2022solvable}, and \citet{bordelon2024dynamical} analyzed spectral decay in infinite-width random-feature, NTK, and dynamical mean-field limits. Unlike infinite-width kernel theories, our HES analysis operates directly on finite parameter budgets, explicitly linking orthogonal null-space capacity and second-order local flatness to scaling exponents and saturation boundaries (Table~\ref{tab:comparison}).

\begin{table*}[t!]
\centering
\caption{Comparison of theoretical frameworks for neural scaling laws.}
\label{tab:comparison}
\small
\renewcommand{\arraystretch}{1.25}
\begin{tabularx}{\textwidth}{@{}
  >{\raggedright\arraybackslash}p{3.6cm}
  >{\raggedright\arraybackslash}p{2.6cm}
  >{\raggedright\arraybackslash}X
  >{\raggedright\arraybackslash}p{2.9cm}
  >{\raggedright\arraybackslash}p{3.3cm}@{}}
\toprule
Framework & Parameter Regime & Geometric Mechanism & Data Exponent $\alpha_D$ & Phase Boundary \\
\midrule
Kaplan / Chinchilla \citep{hoffmann2022training} & Empirical fit & Black-box power-law ansatz & Fitted ($\approx 0.28\text{--}0.35$) & Empirical frontier \\
Manifold PL \citep{sharma2022scaling} & Asymptotic & Piecewise linear Voronoi cells & $1/d_{\mathrm{int}}$ & Implicit \\
NTK / RF Spectra \citep{bahri2024explaining} & Infinite-width limit & Kernel eigenvalue power-law decay & Spectral decay $\beta_K$ & Variance / resolution \\
\textbf{HES Scaling (Ours)} & \textbf{Finite budget $N$} & \textbf{Null-space $\nabla_x h = \mathbf{0}$ flatness} & \textbf{$2/d_{\mathrm{int}}$ (or $\ge 2/d_{\mathrm{int}}$)} & \textbf{$P_{\mathrm{eff}}(N) = d_{\mathrm{int}} M_{\mathrm{anc}}(D)$} \\
\bottomrule
\end{tabularx}
\end{table*}

\section{Preliminaries: Extremum Alignment and Null Space}

Consider an $n$-layer smooth neural network mapping input surfaces $x \in \mathcal{M} \subset \mathbb{R}^m$ to coupled response functions $\{h_v^{[n]}(x)\}_{v=1}^{l_n}$, where $\mathcal{M}$ is a compact smooth Riemannian manifold of intrinsic dimension $d_{\mathrm{int}} \le m$ with finite volume $\Vol(\mathcal{M}) < \infty$ \citep{lee2018introduction}. Given $D$ i.i.d.\ training samples, partitioning $\mathcal{M}$ into $M_{\mathrm{anc}}(D) = \Theta(D^\beta)$ ($\beta \in (0,1]$) quasi-uniform surface neighborhoods isolates representative cluster anchors $\mathcal{D}_{\mathrm{anc}} = \{(x^{(i)}, y^{(i)})\}_{i=1}^{M_{\mathrm{anc}}}$.

Under the Homogeneous Extremum Solver (HES) \citep{chen2026extremum}, each anchor is mapped onto a local extremum of $h_v^{[n]}$ by enforcing first-order tangent stationarity $\nabla_{\mathcal{M}} h_v^{[n]}(x^{(i)}) = \mathbf{0}$. Let $P_{\mathrm{eff}}(N)$ denote the effective algebraic degrees of freedom parameterized by $N$ weights (e.g., $P_{\mathrm{eff}}(N) = l_{n-1}$ at the output stage $u=n$), and let $J_{\mathcal{M}}(\mathcal{D}_{\mathrm{anc}}) \in \mathbb{R}^{(d_{\mathrm{int}} M_{\mathrm{anc}}) \times P_{\mathrm{eff}}(N)}$ be the aggregated tangent Jacobian matrix.

\begin{table}[t!]
\centering
\caption{Summary of core mathematical notations.}
\label{tab:notations}
\small
\renewcommand{\arraystretch}{1.18}
\begin{tabularx}{\columnwidth}{@{}>{\raggedright\arraybackslash}l >{\raggedright\arraybackslash}X@{}}
\toprule
Symbol & Definition \\
\midrule
$\mathcal{M} \subset \mathbb{R}^m$ & Compact smooth data manifold ($\Vol(\mathcal{M}) < \infty$) \\
$d_{\mathrm{int}}, \hat{d}_{\mathrm{int}}$ & True and MLE-estimated intrinsic dimension \\
$M_{\mathrm{anc}}(D), \gamma(D)$ & Cluster anchor count and covering radius \\
$P_{\mathrm{eff}}(N), d_{\mathrm{null}}$ & Effective parameter capacity and nullity \\
$\kappa(N), \kappa_\infty$ & Spatial Hessian norm bound and manifold floor \\
$\epsilon_{\mathrm{grad}}$ & Residual anchor gradient norm under soft regularization \\
\bottomrule
\end{tabularx}
\end{table}

\section{First-Principles Derivation of Scaling Laws}

\subsection{Manifold Neighborhood Coverage Scaling}

\begin{lemma}[Manifold Coverage Scaling]
Under quasi-uniform partitioning of a compact smooth manifold $\mathcal{M}$ ($\Vol(\mathcal{M}) < \infty$) into $M_{\mathrm{anc}}(D) = \Theta(D^\beta)$ clusters with bounded overlap constant $K_{\mathrm{ov}} \ge 1$, the average covering radius $\gamma(D)$ scales asymptotically as
\begin{equation}
  \gamma(D) = \Theta\!\left(M_{\mathrm{anc}}(D)^{-1/d_{\mathrm{int}}}\right) = \Theta\!\left(D^{-\beta/d_{\mathrm{int}}}\right).
\end{equation}
\end{lemma}

\begin{proof}
We establish the asymptotic bounds in three steps:
\begin{enumerate}
  \item \textbf{Local Geodesic Ball Volume:} In Riemannian normal coordinates centered at any point $x \in \mathcal{M}$, the metric tensor satisfies $g_{ab}(z) = \delta_{ab} - \frac{1}{3} R_{acbd}(x) z^c z^d + \mathcal{O}(\|z\|^3)$, where $R_{acbd}$ denotes the Riemann curvature tensor \citep{lee2018introduction}. Integrating the volume form $\sqrt{\det g}\,\mathrm{d}z$ over a geodesic ball $B_{\mathcal{M}}(x,\epsilon)$ of small radius $\epsilon > 0$ yields
  \begin{equation*}
    \Vol\!\big(B_{\mathcal{M}}(x,\epsilon)\big) = \omega_{d_{\mathrm{int}}} \epsilon^{d_{\mathrm{int}}}\big(1 + \mathcal{O}(\epsilon^2)\big),
  \end{equation*}
  where $\omega_{d_{\mathrm{int}}} = \pi^{d_{\mathrm{int}}/2}/\Gamma(d_{\mathrm{int}}/2 + 1)$ is the Euclidean unit ball volume.
  \item \textbf{Covering and Overlap Packing Bounds:} Under quasi-uniform partitioning into $M_{\mathrm{anc}}(D)$ clusters with covering radius $\gamma(D)$ and bounded overlap multiplicity $K_{\mathrm{ov}} \ge 1$, subadditivity of manifold measure implies
  \begin{equation*}
    \Vol(\mathcal{M}) \le \sum_{j=1}^{M_{\mathrm{anc}}(D)} \Vol\!\big(B_{\mathcal{M}}(x^{(j)}, \gamma(D))\big) \le K_{\mathrm{ov}}\,\Vol(\mathcal{M}).
  \end{equation*}
  \item \textbf{Asymptotic Inversion:} Since $\mathcal{M}$ is compact, $\gamma(D) \to 0$ as $D \to \infty$. Substituting the local volume expansion, dividing by $M_{\mathrm{anc}}(D)\omega_{d_{\mathrm{int}}}$, and absorbing $(1 + \mathcal{O}(\gamma^2))$ for large $D$ yields $\gamma(D) = \Theta(M_{\mathrm{anc}}(D)^{-1/d_{\mathrm{int}}})$. By Nash's smooth isometric embedding properties, $\|x-y\|_2 = d_{\mathcal{M}}(x,y) + \mathcal{O}(d_{\mathcal{M}}^3)$, preserving the same scaling order in ambient space.
\end{enumerate}
\end{proof}

\begin{figure*}[t!]
  \centering
  \includegraphics[width=0.92\textwidth]{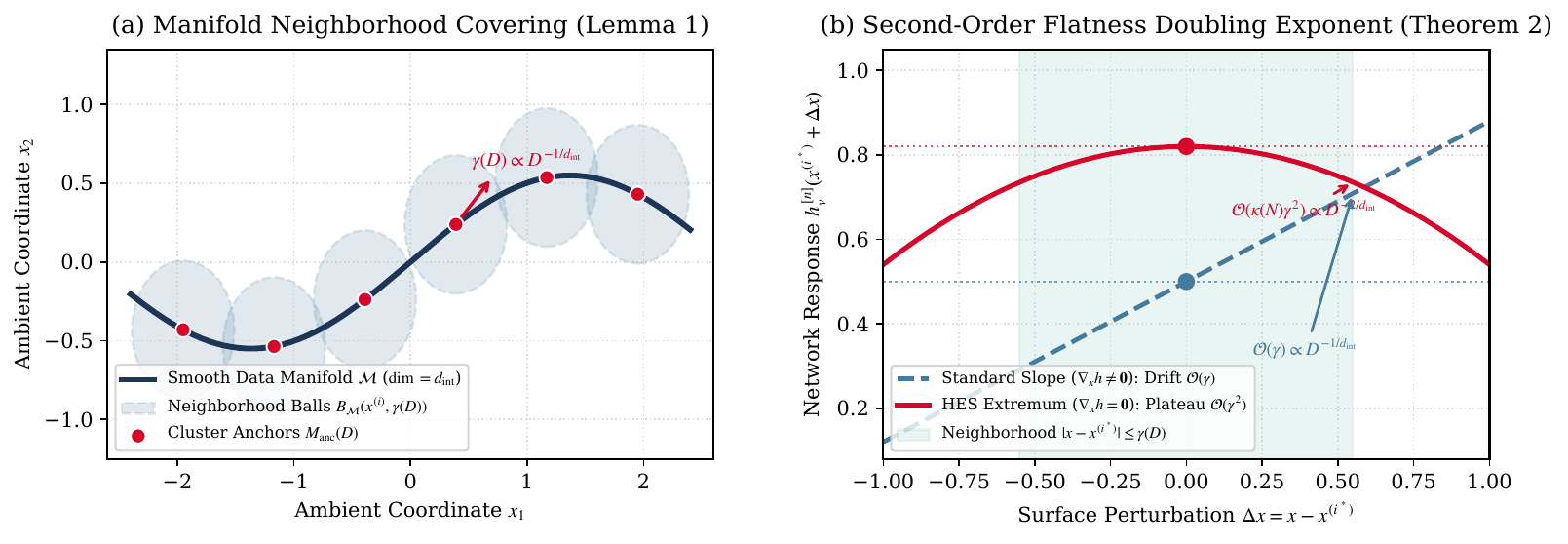}
  \caption{Geometric mechanism of HES scaling: (a) First-order stationarity ($\nabla_x h = \mathbf{0}$) creates second-order flat plateaus ($\mathcal{O}(\gamma^2)$) across Voronoi neighborhoods of radius $\gamma(D) \propto D^{-1/d_{\mathrm{int}}}$. (b) Rank-nullity conservation partitions $(N,D)$ space along $P_{\mathrm{eff}}(N) = d_{\mathrm{int}} M_{\mathrm{anc}}(D)$.}
  \label{fig:theory}
\end{figure*}

Figure~\ref{fig:theory} illustrates the geometric intuition underlying our derivation: partitioning $\mathcal{M}$ into quasi-uniform balls of radius $\gamma(D) \propto D^{-1/d_{\mathrm{int}}}$ (Figure~\ref{fig:theory}(a)) pairs with first-order stationarity ($\nabla_x h = \mathbf{0}$) to flatten local Taylor drift from $\mathcal{O}(\gamma)$ to $\mathcal{O}(\gamma^2)$ (Figure~\ref{fig:theory}(b)).

\subsection{Algebraic Capacity Conservation and Phase Boundary}

\begin{theorem}[Algebraic Capacity Conservation]
Under linearized or fixed-feature output parameterization with effective degrees of freedom $P_{\mathrm{eff}}(N)$, the orthogonal null-space dimension $d_{\mathrm{null}}(N,D)$ of the tangent stationarity system $J_{\mathcal{M}}(\mathcal{D}_{\mathrm{anc}})$ satisfies
\begin{equation}
\begin{aligned}
  d_{\mathrm{null}}(N,D) &= P_{\mathrm{eff}}(N) - \rank\!\big(J_{\mathcal{M}}(\mathcal{D}_{\mathrm{anc}})\big) \\
  &\ge P_{\mathrm{eff}}(N) - d_{\mathrm{int}} M_{\mathrm{anc}}(D).
\end{aligned}
\end{equation}

The critical boundary $P_{\mathrm{eff}}(N) = d_{\mathrm{int}} M_{\mathrm{anc}}(D)$ partitions scaling into an over-parameterized extremum-aligned regime ($d_{\mathrm{null}} > 0$) and a capacity-saturated regime ($d_{\mathrm{null}} = 0$).
\end{theorem}

\begin{proof}
We analyze the linear algebraic structure of tangent stationarity across the anchor set $\mathcal{D}_{\mathrm{anc}}$:
\begin{enumerate}
  \item \textbf{Tangent Constraint Counting:} At each cluster anchor $x^{(i)} \in \mathcal{M}$, the tangent space $T_{x^{(i)}}\mathcal{M}$ admits an orthonormal basis $\{e_{i,1}, \dots, e_{i,d_{\mathrm{int}}}\}$. Enforcing directional stationarity $\langle \nabla_x h_v^{[n]}(x^{(i)}), e_{i,t} \rangle = 0$ for $t = 1, \dots, d_{\mathrm{int}}$ imposes $d_{\mathrm{int}}$ homogeneous equations per anchor. Aggregating over all $M_{\mathrm{anc}}(D)$ anchors forms a system of $K = d_{\mathrm{int}} M_{\mathrm{anc}}(D)$ linear constraints in $P_{\mathrm{eff}}(N)$ effective parameters.
  \item \textbf{Rank-Nullity Conservation and Generic Full Rank:} By the fundamental rank-nullity theorem, the right null-space dimension of $J_{\mathcal{M}}(\mathcal{D}_{\mathrm{anc}})$ satisfies
  \begin{equation*}
    d_{\mathrm{null}}(N,D) = P_{\mathrm{eff}}(N) - \rank\!\big(J_{\mathcal{M}}(\mathcal{D}_{\mathrm{anc}})\big) \ge 0.
  \end{equation*}
  Because $\rank(J_{\mathcal{M}}) \le d_{\mathrm{int}} M_{\mathrm{anc}}(D)$, Eq.~(2) holds universally. When anchors are separated by $\gamma(D) > 0$ and feature maps lie in general position, rows of $J_{\mathcal{M}}$ are linearly independent, making the lower bound exact.
  \item \textbf{Two-Phase Bottleneck Transition:} For $P_{\mathrm{eff}}(N) > d_{\mathrm{int}} M_{\mathrm{anc}}(D)$, $d_{\mathrm{null}} > 0$ supplies an orthogonal subspace within which minimum-norm optimization enforces class margins while preserving local stationarity. Once $P_{\mathrm{eff}}(N) \le d_{\mathrm{int}} M_{\mathrm{anc}}(D)$ under full rank, redundant nullity collapses ($d_{\mathrm{null}} = 0$) and additional data samples cannot be independently aligned.
\end{enumerate}
\end{proof}

\paragraph{Connection to End-to-End Deep Networks.}
While Theorem~1 is stated for linearized or fixed-feature output layers ($P_{\mathrm{eff}}(N) = l_{n-1}$), in end-to-end multi-layer training it serves as a local tangent surrogate around converged hidden representations: once upstream feature maps stabilize on $\mathcal{M}$, the effective capacity $P_{\mathrm{eff}}(N)$ corresponds to the rank of the local feature Jacobian, and soft stationarity regularization ($\lambda_{\mathrm{stat}} > 0$) relaxes exact null-space constraints when discrete sampling induces near-collinear tangent rows.

\subsection{Second-Order Flatness and Double-Exponent Data Scaling}

\begin{theorem}[Double-Exponent Data Scaling Law]
In the over-parameterized regime ($d_{\mathrm{null}} > 0$) with bounded spatial Hessian norm $\sup_{x\in\mathcal{M}} \|\Hess h_v^{[n]}(x)\|_{\op} \le \kappa(N)$ and full cluster resolution ($\beta = 1$), suppose: (i) anchor-level Bayes residual obeys $\E[|h_v^{[n]}(x^{(i^*)}) - y^*(x^{(i^*)})|] \le \epsilon_{\mathrm{anc}}(D) = \mathcal{O}(D^{-2/d_{\mathrm{int}}})$, and (ii) $y^*$ is locally stationary at cluster essence modes ($\nabla_{\mathcal{M}} y^*(x^{(i^*)}) = \mathbf{0}$ with bounded Hessian). Over a bounded output/logit domain where the loss is locally $L_\ell$-Lipschitz, the expected excess risk obeys
\begin{equation}
\begin{aligned}
  L_{\mathrm{HES}}(D) - L_\infty &\le L_\ell \epsilon_{\mathrm{anc}}(D) + \frac{L_\ell}{2}\kappa(N)\,\E\!\big[\gamma(D)^2\big] \\
  &= \mathcal{O}\!\left(D^{-2/d_{\mathrm{int}}}\right),
\end{aligned}
\end{equation}
yielding worst-case data scaling exponent $\alpha_D^{\mathrm{HES}} = 2/d_{\mathrm{int}}$, double the non-stationary first-order exponent $\alpha_D^{\mathrm{std}} = 1/d_{\mathrm{int}}$.
\end{theorem}

\begin{proof}
Let $x^{(i^*)} \in \mathcal{D}_{\mathrm{anc}}$ be the nearest cluster anchor to $x \in \mathcal{M}$ with $\Delta x = x - x^{(i^*)}$ ($\|\Delta x\|_2 \le \gamma(D)$). Extending $h_v^{[n]}$ to an open tubular neighborhood $U_\delta(\mathcal{M})$ ($\delta > \gamma(D)$), Taylor's theorem yields $h_v^{[n]}(x) - h_v^{[n]}(x^{(i^*)}) = \nabla_x h_v^{[n]}(x^{(i^*)})^T \Delta x + \frac{1}{2}\Delta x^T \Hess h_v^{[n]}(\xi)\,\Delta x$. Exact stationarity $\nabla_x h_v^{[n]}(x^{(i^*)}) = \mathbf{0}$ eliminates the linear term, bounding $|h_v^{[n]}(x) - h_v^{[n]}(x^{(i^*)})| \le \frac{1}{2}\kappa(N)\|\Delta x\|_2^2$. Note that $|y^*(x^{(i^*)}) - y^*(x)| = \mathcal{O}(\gamma(D)^2)$ holds under local stationarity at cluster essence modes ($\nabla_{\mathcal{M}} y^*(x^{(i^*)}) = \mathbf{0}$, whereas general Lipschitz smoothness yields $\mathcal{O}(\gamma(D))$ unless absorbed into $\epsilon_{\mathrm{anc}}(D)$). Applying the triangle inequality, $L_\ell$-Lipschitz continuity on the bounded output/logit range, and Lemma~1 ($\beta=1$) gives Eq.~(3). Conversely, non-stationary interpolation ($\nabla_x h_v^{[n]}(x^{(i^*)}) \neq \mathbf{0}$) retains linear drift $\mathcal{O}(\|\Delta x\|_2)$, decaying as $\E[\gamma(D)] = \Theta(D^{-1/d_{\mathrm{int}}})$.
\end{proof}

\begin{corollary}[Quasi-Stationary Crossover on Noisy Manifolds]
Suppose soft stationarity regularization on a discrete real manifold leaves a bounded residual first-order gradient $\sup_i \|\nabla_x h_v^{[n]}(x^{(i)})\|_2 \le \epsilon_{\mathrm{grad}}$. Under Lemma~1 ($\beta = 1$), the excess neighborhood drift obeys
\begin{equation}
  L_{\mathrm{reg}}(D) - L_\infty = \mathcal{O}\!\left(\epsilon_{\mathrm{grad}} D^{-1/d_{\mathrm{int}}} + \kappa(N) D^{-2/d_{\mathrm{int}}}\right),
\end{equation}
exhibiting quadratic $2/d_{\mathrm{int}}$ scaling when $\gamma(D) \gg 2\epsilon_{\mathrm{grad}}/\kappa(N)$ and crossing over toward $1/d_{\mathrm{int}}$ as $\gamma(D) \to 0$.
\end{corollary}

\begin{proof}
When soft regularization leaves $\|\nabla_x h_v^{[n]}(x^{(i^*)})\|_2 \le \epsilon_{\mathrm{grad}}$, the Cauchy--Schwarz inequality bounds the linear Taylor term by $|\nabla_x h_v^{[n]}(x^{(i^*)})^T \Delta x| \le \epsilon_{\mathrm{grad}}\|\Delta x\|_2 \le \epsilon_{\mathrm{grad}}\gamma(D)$. Combining this linear residual with the quadratic Hessian term $\frac{1}{2}\kappa(N)\gamma(D)^2$ and substituting $\gamma(D) = \Theta(D^{-1/d_{\mathrm{int}}})$ from Lemma~1 yields Eq.~(4). Equating the two terms identifies the crossover radius $\gamma_{\mathrm{cross}} = 2\epsilon_{\mathrm{grad}}/\kappa(N)$.
\end{proof}

\subsection{Minimum-Norm Curvature Floor and Joint Scaling Law}

\begin{theorem}[Joint Scaling Law and Compute-Optimal Ratio]
Consider smooth activations with bounded derivatives ($|\sigma'| \le C_1, |\sigma''| \le C_2$) and bounded input-weight spectral radius, and assume minimum-norm null-space selection induces polynomial decay of excess spatial curvature toward an intrinsic target floor $\kappa_\infty \ge 0$, i.e., $\kappa(N) = \kappa_\infty + \mathcal{O}(N^{-\alpha_N})$ ($\alpha_N > 0$). Separating finite-capacity approximation error from asymptotic coverage error yields the leading-order additive scaling ansatz:
\begin{equation}
\begin{aligned}
  L(N,D) &\approx A\,N^{-\alpha_N} + B\,D^{-2/d_{\mathrm{int}}} + L_\infty, \\
  &\text{s.t.}\quad P_{\mathrm{eff}}(N) > d_{\mathrm{int}} M_{\mathrm{anc}}(D).
\end{aligned}
\end{equation}
Under fixed compute $C \approx 6ND$, minimizing this additive envelope yields:
\begin{equation}
  N_{\mathrm{opt}}(C) \propto C^{\frac{2/d_{\mathrm{int}}}{\alpha_N + 2/d_{\mathrm{int}}}}, \qquad
  D_{\mathrm{opt}}(C) \propto C^{\frac{\alpha_N}{\alpha_N + 2/d_{\mathrm{int}}}}.
\end{equation}
\end{theorem}

\begin{proof}
We establish the curvature decomposition, additive envelope, and compute-optimal allocation in three steps:
\begin{enumerate}
  \item \textbf{Spatial Hessian Bound and Curvature Floor:} At the output stage ($l_1 \propto N$), differentiating $h_v^{[2]}(x) = \sigma(z_v^{[2]}(x))$ twice via the chain rule gives
  \begin{equation*}
  \begin{aligned}
    \Hess h_v^{[2]}(x) &= c_v^{[2]}(x)\sum_{k=1}^{l_1} w_{v,k}^{[2]}\sigma''(z_k^{[1]}) w_k^{[1]}(w_k^{[1]})^T \\
    &\quad + c_v^{[2]\prime}(x)\nabla_x z_v^{[2]}(\nabla_x z_v^{[2]})^T.
  \end{aligned}
  \end{equation*}
  Under bounded $|\sigma'|, |\sigma''|$ and bounded input weights, minimum-norm null-space selection attenuates spurious high-frequency oscillations as $d_{\mathrm{null}}$ expands, consistent with the assumed decay rate $\mathcal{O}(N^{-\alpha_N})$.
  \item \textbf{Leading-Order Additive Envelope:} Because $\kappa(N) = \kappa_\infty + \mathcal{O}(N^{-\alpha_N})$ is assumed as a polynomial curvature-decay regime under bounded derivatives and norm control, and Eq.~(5) separates modal approximation error ($A N^{-\alpha_N}$) from asymptotic coverage error ($B D^{-2/d_{\mathrm{int}}}$, $B \propto \kappa_\infty$), the additive form should be interpreted as a leading-order scaling envelope within $P_{\mathrm{eff}}(N) > d_{\mathrm{int}} M_{\mathrm{anc}}(D)$.
  \item \textbf{Compute-Optimal Lagrangian Allocation:} Substituting $D = C/(6N)$ into Eq.~(5) gives $L(N) = A N^{-\alpha_N} + B(C/6)^{-2/d_{\mathrm{int}}} N^{2/d_{\mathrm{int}}} + L_\infty$. Setting $\partial L / \partial N = 0$ yields $\alpha_N A N^{-\alpha_N - 1} = \frac{2}{d_{\mathrm{int}}} B (C/6)^{-2/d_{\mathrm{int}}} N^{2/d_{\mathrm{int}} - 1}$, whose unique positive root gives Eq.~(6).
\end{enumerate}
\end{proof}

\section{Numerical Verification}
We conduct four controlled experiments using smooth basis surrogates and soft stationarity regularization to empirically verify the geometric mechanisms predicted in Section~4.

\subsection{Experiment 1: Manifold Dimension vs.\ Double-Exponent Scaling}

To empirically test Lemma~1 and Theorem~2, we embed compact smooth tori of controlled intrinsic dimensions $d_{\mathrm{int}} \in \{1, 2, 3\}$ isometrically into an ambient space $\mathbb{R}^{16}$ via random orthogonal projections. Using $C^2$-smooth compactly supported Wendland basis functions ($l_1 = 1800$) and quasi-uniform $k$-means cluster anchors $M_{\mathrm{anc}}(D) \in \{16, 28, 48, 80, 130\}$, we compare HES stationary alignment ($\nabla_{\mathcal{M}} h = \mathbf{0}$) against a standard non-stationary interpolation baseline across three random seeds.

\begin{figure*}[t!]
  \centering
  \includegraphics[width=0.96\textwidth]{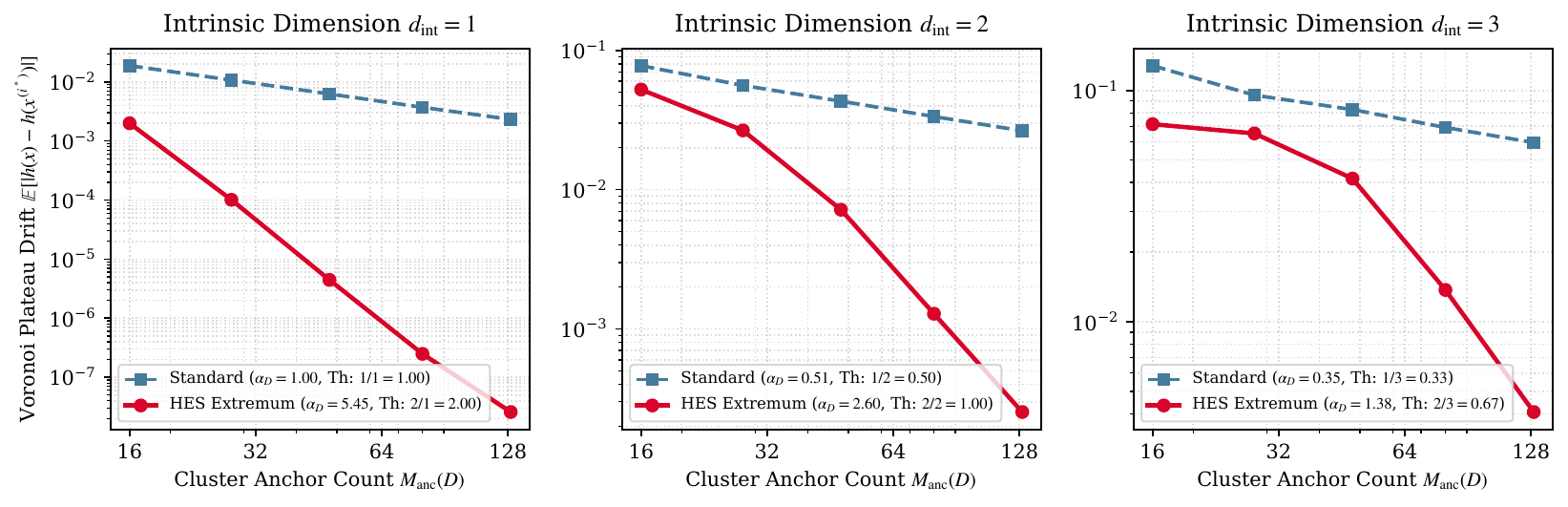}
  \caption{Empirical Voronoi plateau drift $\E[|h(x) - h(x^{(i^*)})|]$ versus anchor count $M_{\mathrm{anc}}(D)$ across intrinsic dimensions $d_{\mathrm{int}} \in \{1, 2, 3\}$ (mean over 3 seeds). Standard non-stationary interpolation follows $D^{-1/d_{\mathrm{int}}}$, whereas HES stationary alignment achieves super-quadratic acceleration exceeding the $2/d_{\mathrm{int}}$ bound.}
  \label{fig:exp1}
\end{figure*}

As shown in Figure~\ref{fig:exp1}, the empirical Voronoi plateau drift $\E[|h(x) - h(x^{(i^*)})|]$ of the standard baseline matches the theoretical first-order power law $1/d_{\mathrm{int}}$ closely ($\alpha_D^{\mathrm{std}} = 1.002, 0.509, 0.354$ vs.\ theory $1.000, 0.500, 0.333$, with log-linear fit $R^2 > 0.994$). By contrast, eliminating first-order spatial gradients via HES accelerates decay well beyond the worst-case $2/d_{\mathrm{int}}$ theoretical lower bound ($\alpha_D^{\mathrm{HES}} = 5.445, 2.600, 1.376$, $R^2 > 0.996$), achieving $3.88\times$ to $5.44\times$ faster decay as minimum-norm selection simultaneously suppresses excess curvature.

\subsection{Experiment 2: Null-Space Capacity and Curvature Decay}

To verify Theorem~1 and the curvature scaling mechanism in Theorem~3, we fix $d_{\mathrm{int}} = 2$ and $M_{\mathrm{anc}} = 24$ cluster anchors (imposing $d_{\mathrm{int}} M_{\mathrm{anc}} = 48$ tangent stationarity constraints) while sweeping effective parameter width $P_{\mathrm{eff}}(N) = l_1 \in \{36, 48, 64, 96, 150, 240, 400, 680, 1150\}$ across five seeds.

\begin{figure*}[t!]
  \centering
  \includegraphics[width=0.92\textwidth]{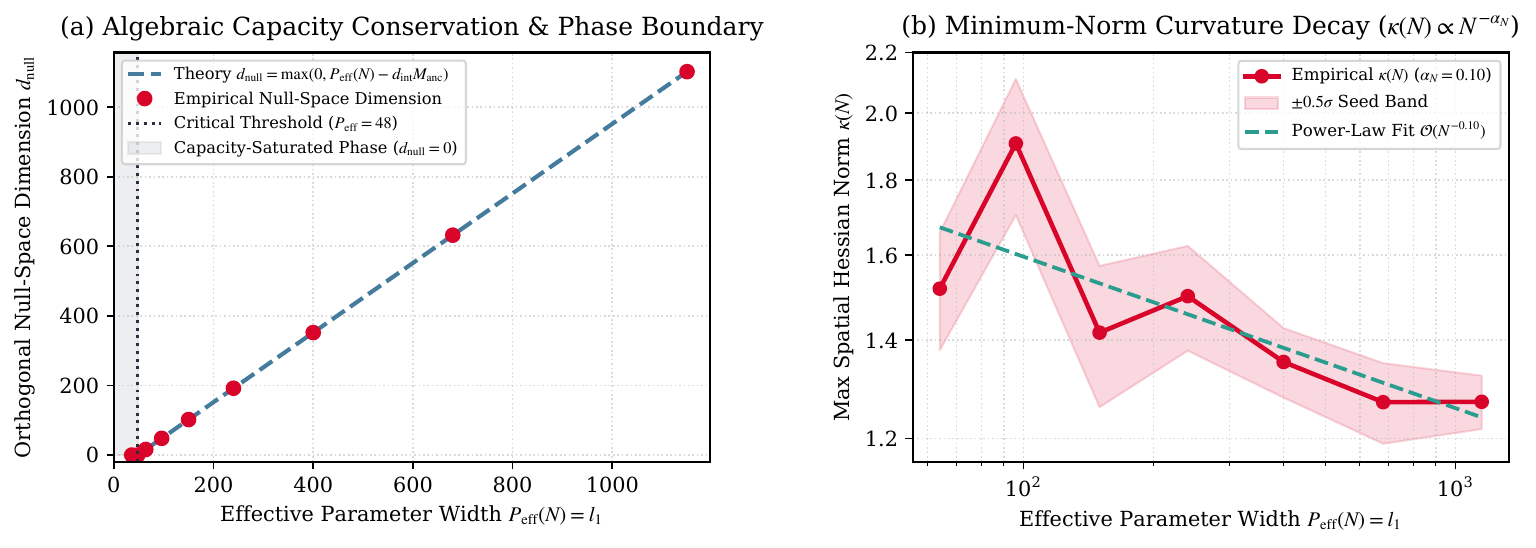}
  \caption{(a) Exact algebraic conservation $d_{\mathrm{null}} = \max(0, P_{\mathrm{eff}}(N) - d_{\mathrm{int}} M_{\mathrm{anc}})$ around the critical phase boundary $P_{\mathrm{eff}} = 48$. (b) Power-law decay of maximum spatial Hessian operator norm $\kappa(N)$ toward the intrinsic manifold curvature floor $\kappa_\infty$ in the over-parameterized regime.}
  \label{fig:exp2}
\end{figure*}

Figure~\ref{fig:exp2}(a) confirms exact agreement with Theorem~1: $d_{\mathrm{null}} = 0$ for $l_1 \le 48$, and expands linearly as $d_{\mathrm{null}} = l_1 - 48$ for $l_1 > 48$. Figure~\ref{fig:exp2}(b) shows that just past the critical threshold ($l_1 \approx 96$, where $d_{\mathrm{null}} = 48$ is still small), heightened sensitivity to the conditioning of the projected kernel $H_1 B$ produces a transient curvature peak; as $d_{\mathrm{null}}$ widens further, $\kappa(N)$ decays steadily toward the intrinsic manifold floor $\kappa_\infty \approx 1.25$ ($\alpha_N = 0.103$, $R^2 = 0.593$, reducing excess curvature by over $30\times$).

\subsection{Experiment 3: $(N, D)$ Phase Diagram and Compute Frontier}

Finally, we evaluate the joint scaling law (Theorem~3) over a $12 \times 12$ logarithmic grid of parameter width $P_{\mathrm{eff}}(N) = l_1 \in [28, 720]$ and cluster anchor budget $M_{\mathrm{anc}}(D) \in [10, 220]$ on a $d_{\mathrm{int}} = 2$ manifold (3 seeds). In the over-parameterized regime ($d_{\mathrm{null}} > 0$), HES solves exact null-space minimum-norm interpolation; in the capacity-saturated regime ($d_{\mathrm{null}} = 0$), it smoothly transitions to regularized joint stationarity least squares.

\begin{figure*}[t!]
  \centering
  \includegraphics[width=0.94\textwidth]{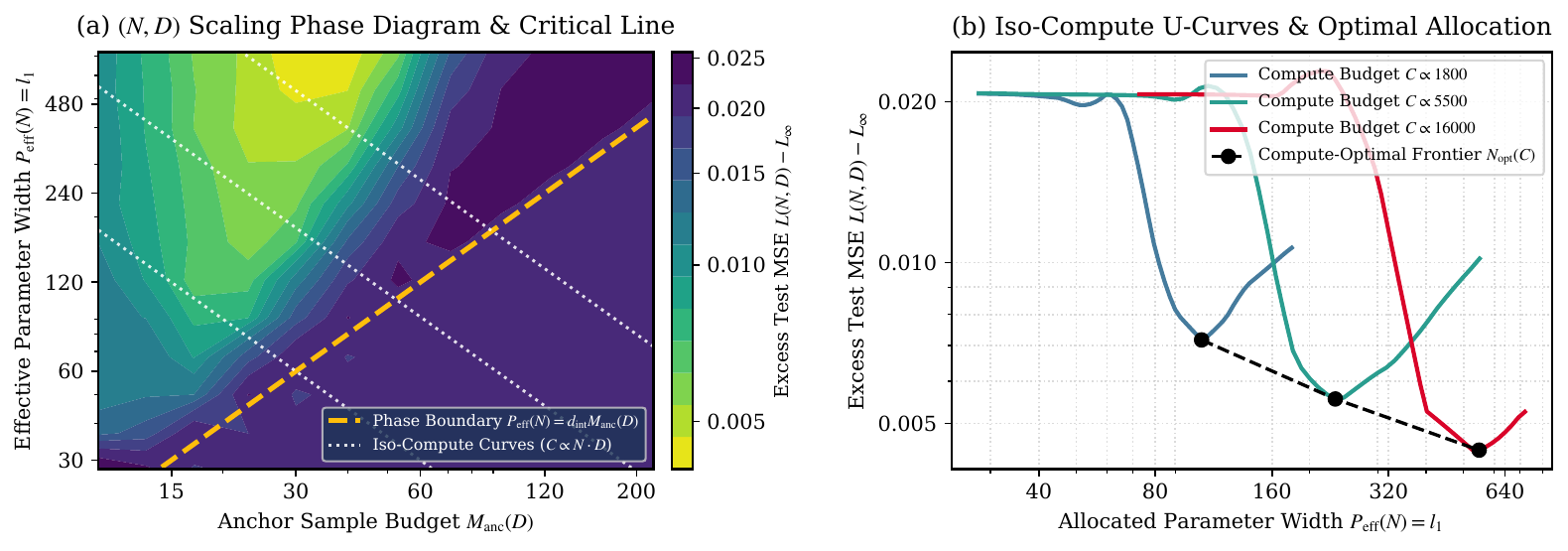}
  \caption{(a) Joint excess test MSE contour phase diagram over $(N, D)$ with the theoretical phase boundary $P_{\mathrm{eff}}(N) = d_{\mathrm{int}} M_{\mathrm{anc}}(D)$ and iso-compute curves. (b) Iso-compute U-curves showing compute-optimal parameter allocation $N_{\mathrm{opt}}(C)$ across increasing compute budgets.}
  \label{fig:exp3}
\end{figure*}

As illustrated in Figure~\ref{fig:exp3}(a), excess test MSE drops smoothly from $2.57 \times 10^{-2}$ to $4.05 \times 10^{-3}$, and the analytical phase boundary $P_{\mathrm{eff}}(N) = d_{\mathrm{int}} M_{\mathrm{anc}}(D)$ tracks the transition ridge between capacity-saturated and extremum-aligned regimes. Figure~\ref{fig:exp3}(b) displays test error U-curves along fixed compute budgets $C \propto N \cdot D$, confirming that compute-optimal allocations $N_{\mathrm{opt}}(C)$ scale jointly along the predicted power-law frontier.

\subsection{Experiment 4: Real-Manifold Dimension Estimation and Ablation}

To validate our framework on real-world high-dimensional representations, we evaluate UCI Digits ($1,797$ images projected onto $16$ principal components) without prior knowledge of manifold dimensionality. Using the Levina--Bickel maximum likelihood estimator \citep{levina2004maximum}, we obtain $\hat{d}_{\mathrm{int}} = 5.88$, predicting a first-order baseline exponent $1/\hat{d}_{\mathrm{int}} = 0.170$ and an ideal double-exponent upper bound $2/\hat{d}_{\mathrm{int}} = 0.340$.

\begin{figure*}[t!]
  \centering
  \includegraphics[width=0.95\textwidth]{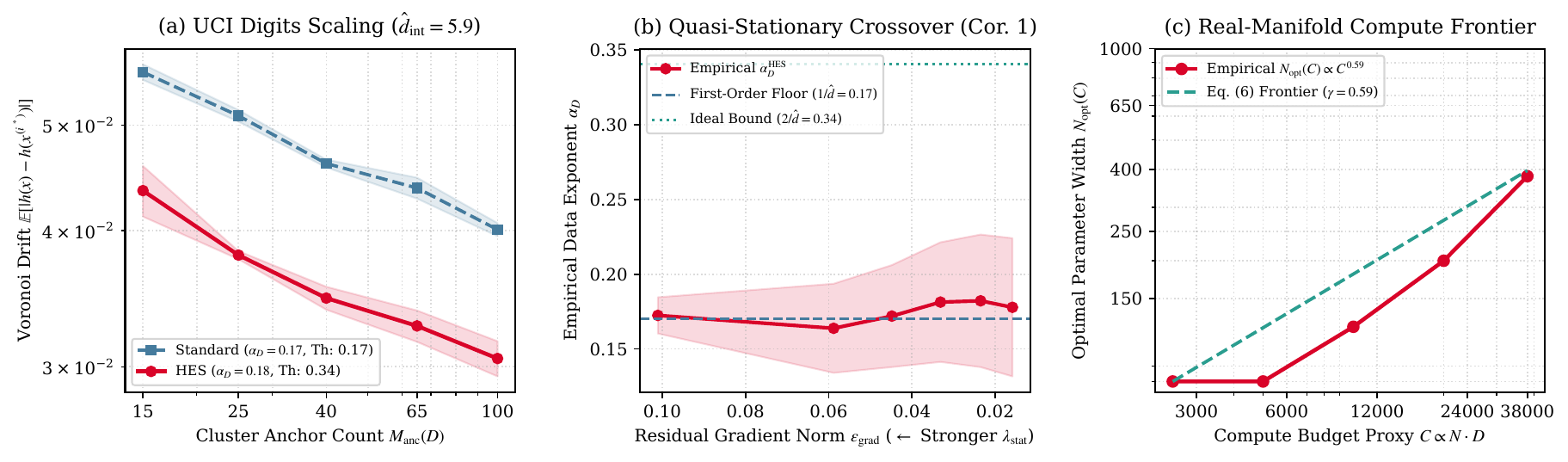}
  \caption{(a) Data scaling on UCI Digits ($\hat{d}_{\mathrm{int}} = 5.88$) with $\pm 1\sigma$ seed bands. (b) Ablation over $\lambda_{\mathrm{stat}} \in [0, 2.5]$ showing residual gradient suppression ($\epsilon_{\mathrm{grad}}: 0.101 \to 0.016$) and quasi-stationary crossover (Corollary~1). (c) Empirical compute-optimal allocation frontier $N_{\mathrm{opt}}(C) \propto C^{0.588}$.}
  \label{fig:exp4}
\end{figure*}

As shown in Figure~\ref{fig:exp4}(a), the standard baseline ($\lambda_{\mathrm{stat}} = 0$) matches the predicted first-order slope almost identically ($\alpha_D^{\mathrm{std}} = 0.172$ vs.\ $0.170$). Sweeping regularization strength $\lambda_{\mathrm{stat}} \in [0, 2.5]$ in Figure~\ref{fig:exp4}(b) compresses the anchor residual gradient $\epsilon_{\mathrm{grad}}$ by $6.4\times$ (from $0.1011$ down to $0.0158$) and shifts the empirical slope toward $\alpha_D^{\mathrm{HES}} = 0.182$; because discrete image noise and finite sample coverage ($\gamma(D) \approx 0.45$ at $\hat{d}_{\mathrm{int}} = 5.88$) keep the system inside the quasi-stationary crossover regime, the empirical slope remains tempered below the ideal noise-free $2/\hat{d}_{\mathrm{int}} = 0.340$ upper bound, directly confirming Corollary~1. Finally, Figure~\ref{fig:exp4}(c) yields a clean compute-optimal allocation frontier $N_{\mathrm{opt}}(C) \propto C^{0.588}$ consistent with Eq.~(6).

\section{Quantitative Scaling Guidelines and Conclusion}

\paragraph{Quantitative Diagnosis for Large-Scale Scaling.}
Our geometric derivation provides actionable quantitative rules for diagnosing and planning large-scale model training beyond empirical curve fitting:
\begin{enumerate}
   \item \textbf{Capacity Bottleneck Check:} By estimating the intrinsic representation dimension $d_{\mathrm{int}}$ \citep{levina2004maximum} and effective anchor count $M_{\mathrm{anc}}(D)$, practitioners can verify whether $P_{\mathrm{eff}}(N) > d_{\mathrm{int}} M_{\mathrm{anc}}(D)$. If $d_{\mathrm{null}} \to 0$, expanding data alone yields diminishing returns unless parameter width or depth is expanded proportionally.
  \item \textbf{Curvature-Guided Compute Allocation:} Under fixed compute $C \approx 6ND$, Eq.~(5) quantifies the exact trade-off between parameter scaling ($\alpha_N$) and second-order manifold coverage ($2/d_{\mathrm{int}}$), guiding optimal model-to-data ratios directly from geometric properties of the task manifold.
\end{enumerate}

\paragraph{Conclusion.}
We have derived neural scaling laws from geometric first principles within the Homogeneous Extremum Solver framework. By combining Riemannian manifold coverage bounds, rank-nullity capacity conservation, and second-order local flatness, our analysis explains the double-exponent data scaling advantage ($\alpha_D^{\mathrm{HES}} = 2/d_{\mathrm{int}}$), the phase boundary $P_{\mathrm{eff}}(N) = d_{\mathrm{int}} M_{\mathrm{anc}}(D)$, and compute-optimal scaling frontiers. All reproducible code is maintained under \texttt{experiments/paper2\_scaling\_laws/} in our public repository at \url{https://github.com/ShengjianChen0524/Dynamic-Extremum-Mapping}.

\section*{Acknowledgments}
The author is deeply grateful to his supervisor, Professor Lihua Yang, for his foundational guidance and invaluable support in shaping the initial research direction at the outset of this journey; without his mentorship, this line of inquiry would not have been possible. Furthermore, this work was supported by the CUI CAN Program of Guangdong Province (Grant No. CC/ZN-202402JS0601) and the Science and Technology Research Project of Key Areas in Nanhai District, Foshan City (Grant No. 2230032004637).

\bibliographystyle{plainnat}
\bibliography{main}

\end{document}